\documentclass[letterpaper]{article} % DO NOT CHANGE THIS
\usepackage{aaai2027}  % DO NOT CHANGE THIS
\usepackage[hyphens]{url}  % DO NOT CHANGE THIS
\usepackage{graphicx} % DO NOT CHANGE THIS
\usepackage{natbib}  % DO NOT CHANGE THIS AND DO NOT ADD ANY OPTIONS TO IT
\usepackage{caption} % DO NOT CHANGE THIS AND DO NOT ADD ANY OPTIONS TO IT
\usepackage{algorithm}
\usepackage{algorithmic}
\usepackage{amsmath}

\usepackage{multirow}
\usepackage{makecell}
\usepackage{amssymb}

\usepackage{newfloat}
\usepackage{listings}
\DeclareCaptionStyle{ruled}{labelfont=normalfont,labelsep=colon,strut=off} % DO NOT CHANGE THIS
\floatstyle{ruled}
\newfloat{listing}{tb}{lst}{}
\floatname{listing}{Listing}

\usepackage{booktabs}

\title{AntiUAV3D: A Large-Scale Benchmark for Monocular 3D UAV Detection \\ in the Wild}

\author{
    Shuai Tang\textsuperscript{\rm 1, \rm 2},
    Muye Li\textsuperscript{\rm 1},
    Jiale Wang\textsuperscript{\rm 3},
    Shenghui Huang\textsuperscript{\rm 1},\\
    Hai Wu\textsuperscript{\rm 2}\corresponding,
    Qingyao Wu\textsuperscript{\rm 1}\corresponding,
    Ke Chen\textsuperscript{\rm 2}
}

\affiliations{
    \textsuperscript{\rm 1}South China University of Technology, Guangzhou, China\\
    \textsuperscript{\rm 2}Pengcheng Laboratory, Shenzhen, China\\
    \textsuperscript{\rm 3}University of Michigan\\
    ftstang@mail.scut.edu.cn,
    wuh05@pcl.ac.cn,
    qyw@scut.edu.cn
}

\begin{document}

\maketitle

\begin{abstract}
In-the-wild monocular 3D UAV detection jointly estimates the category, 3D location, size, and pose of objects, providing a rapid and low-cost solution for anti-UAV perception in 3D space. However, existing anti-UAV datasets primarily focus on 2D detection and tracking, while available 3D annotations remain limited in scale and scene diversity, restricting detector training and unified evaluation. To address this issue, we introduce \textbf{AntiUAV3D}, a large-scale monocular 3D UAV detection benchmark comprising \textbf{154,480} real-world frames and \textbf{600,000} simulated frames with accurate 3D bounding boxes. It covers diverse UAV categories, distances, scales, orientations, backgrounds, illumination, and weather conditions. We further benchmark representative state-of-the-art monocular 3D detectors on AntiUAV3D, revealing the difficulty of accurate depth estimation for small, distant, and arbitrarily oriented UAVs. To tackle this challenge, we propose \textbf{MonoUAV3D}, a geometry-guided detector with a rotation-aware depth module. The module estimates the camera-vertical physical height from predicted 3D size and roll-pitch orientation, computes geometric depth through perspective projection, and predicts a residual correction using local object features and geometric-depth uncertainty. On the AntiUAV3D-real test set, MonoUAV3D improves 3D AP by \textbf{9.83 points} and reduces localization error by \textbf{1.91\,m} compared with the latest method, demonstrating the advance of our method. 
\end{abstract}

\begin{links}
    \link{Code}{https://github.com/stanginch/AntiUAV3D}
    % \link{Datasets}{https://aaai.org/example/datasets}
    % \link{Extended version}{https://aaai.org/example/extended-version}
\end{links}

\section{Introduction}

The rapid proliferation of unmanned aerial vehicles (UAVs) has created an increasing demand for reliable anti-UAV perception in airspace security, critical-infrastructure protection, and low-altitude traffic management. Existing vision-based studies mainly focus on UAV detection and tracking from RGB or infrared observations \cite{jiang2021antiuav,zhao2022vision,xie2025cst}. In contrast to 2D detection, monocular 3D detection estimates the 3D location, physical size, and three-dimensional orientation of an airborne object, providing essential information for distance assessment, motion analysis, and subsequent interception. Despite the low cost, flexible deployment, and passive sensing capability of monocular cameras, monocular 3D UAV detection remains underexplored.

\begin{figure}[t]
  \centering
  \includegraphics[width=\columnwidth]{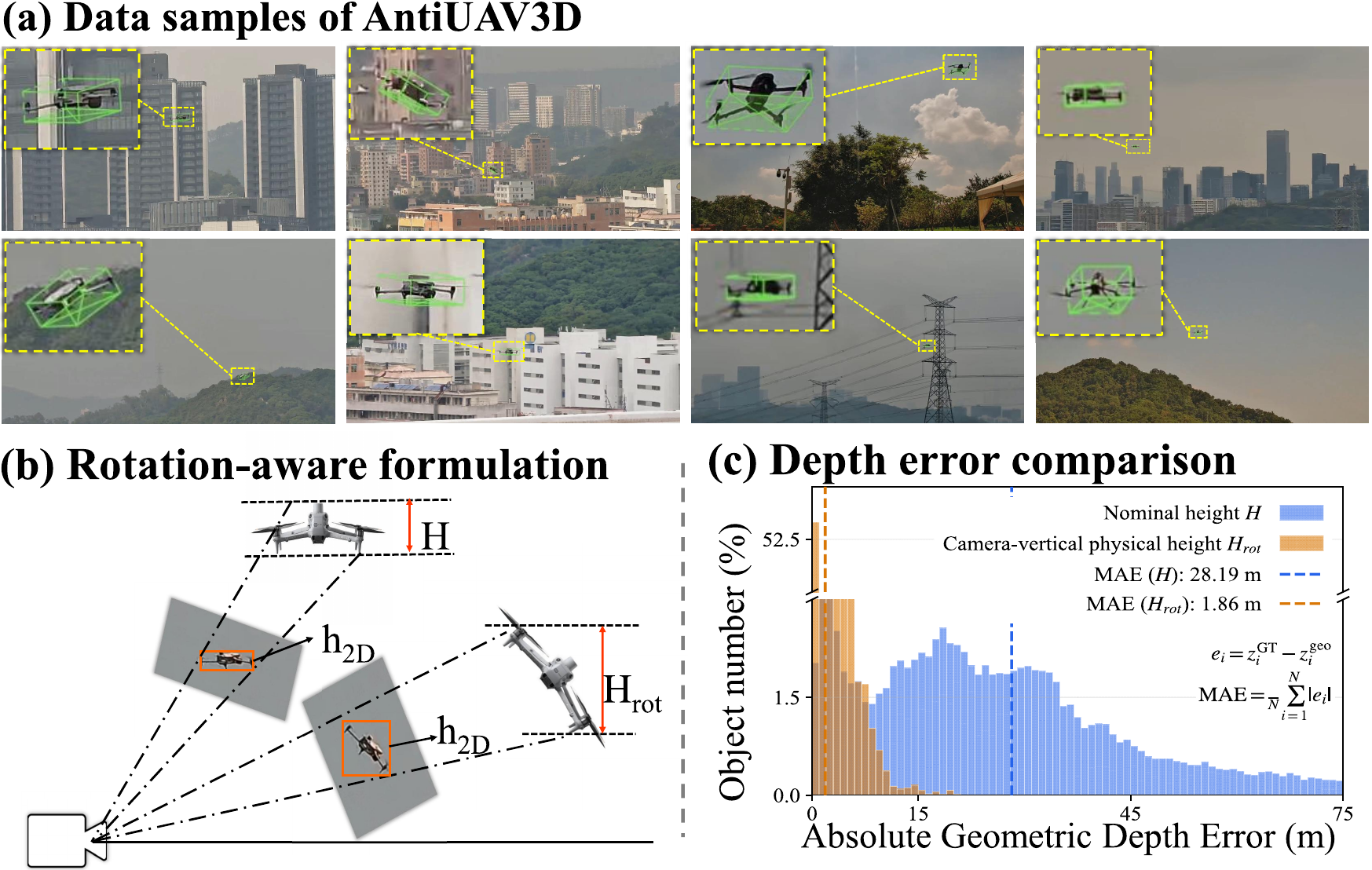}
      \caption{
    (a) Real-world representative samples of AntiUAV3D.
    (b) Conventional geometric depth estimation uses the nominal object height
    $H$, whereas the proposed rotation-aware formulation uses the
    camera-vertical physical height $H_{\mathrm{rot}}$ to account for UAV
    roll and pitch variations.
    (c) Geometric depth error comparison.
    }
  \label{fig:motivation}
\end{figure}

Most monocular 3D detectors are designed for autonomous driving scenarios and estimate 3D attributes using geometric projection, keypoints, depth-aware features, or Transformer-based object queries \cite{zhang2021monoflex,lu2021gupnet,huang2022monodtr,zhang2023monodetr,pu2025monodgp}. However, UAVs often appear as small and distant objects whose appearance varies significantly with scale, background, illumination, weather, and orientation. Unlike road objects constrained by the ground plane, UAVs may undergo large roll, pitch, and yaw variations, making monocular 3D localization considerably more difficult.

The lack of suitable data further limits research in this area. Existing anti-UAV benchmarks mainly support 2D detection or tracking and generally provide image-plane bounding boxes rather than 3D annotations \cite{jiang2021antiuav,zhao2022vision,xie2025cst}. They mostly cannot directly support the evaluation of object depth, 3D size, and six-degree-of-freedom (6-DoF) pose. Although there are a few 3D UAV datasets~\cite{MAV6D}, there is a lack of diversity in the scenarios. To accelerate this research, we introduce \textbf{AntiUAV3D}, a large-scale dataset and benchmark comprising \textbf{154,480} real-world frames (\textbf{AntiUAV3D-real}) and \textbf{600,000} simulated frames (\textbf{AntiUAV3D-sim}), which collectively capture diverse backgrounds, illumination conditions, and object orientations. As shown in Fig.~\ref{fig:motivation}(a), the real subset is collected using two Real-Time Kinematic (RTK)-equipped UAV models, DJI M4E and M400, which provide accurate position and orientation references for 3D annotation. The simulated subset is collected using CARLA \cite{dosovitskiy2017carla} with enriched object categories, scenes, illumination, weather conditions, and flight poses. Based on AntiUAV3D, we further benchmark representative monocular 3D object detection methods and systematically compare their performance in UAV detection, 3D localization, size estimation, and pose estimation.

Beyond the lack of data, depth estimation is a fundamental challenge in monocular 3D UAV detection. Existing geometry-guided methods commonly estimate object depth from the camera focal length, the physical object height, and its projected 2D height \cite{lu2021gupnet,zhang2021monoflex,pu2025monodgp}. Such formulations implicitly assume that the physical height used for projection is aligned with the camera vertical direction. Although this assumption is often reasonable for ground objects with constrained poses, it does not hold for freely rotating UAVs. As shown in Fig.~\ref{fig:motivation}(b), when a UAV undergoes roll or pitch rotation, its camera-vertical physical height changes from the nominal height $H$ to a rotation-dependent height $H_{\mathrm{rot}}$. Directly using the nominal height therefore introduces systematic bias into the geometric depth estimate. The problem is particularly severe for small and distant UAVs because minor errors in projected height can be amplified into large depth errors. Fig.~\ref{fig:motivation}(c) shows that using the rotation-aware vertical height substantially reduces such errors.

Motivated by this observation, we propose \textbf{MonoUAV3D}, a geometry-guided monocular 3D detector tailored to small, distant, and arbitrarily oriented UAVs. Its core component is the \textbf{Rotation-Aware Depth (RAD)} module, which explicitly models the effects of object size and roll--pitch orientation on the camera-vertical physical extent to obtain a rotation-aware geometric depth estimate. The RAD module further combines local object features with geometric-depth uncertainty to predict a residual depth correction and calibrates the geometric and residual uncertainties for reliable final depth estimation. By integrating physically interpretable projection constraints with data-driven correction, MonoUAV3D effectively alleviates the severe depth ambiguity in long-range UAV detection.

Our main contributions are summarized as follows:
\begin{itemize}
    \item We introduce \textbf{AntiUAV3D}, a large-scale benchmark for monocular 3D UAV detection, comprising \textbf{154,480} RTK-assisted real-world frames and \textbf{600,000} simulated frames with 3D bounding boxes and 6-DoF poses under diverse scenes, illumination, and weather conditions.

    \item We propose \textbf{MonoUAV3D}, a geometry-guided monocular 3D detector whose core component is the \textbf{RAD} module. RAD combines rotation-aware geometric depth estimation, local residual correction, and uncertainty calibration, substantially improving depth estimation for small, distant, and arbitrarily oriented UAVs.

    \item MonoUAV3D achieves state-of-the-art performance, improving 3D AP by \textbf{9.83 \%} and reducing localization error by \textbf{1.91\,m} compared with the latest monocular 3D detection method.
\end{itemize}

\begin{table}[t]
\centering
\setlength{\tabcolsep}{2.5pt}
\renewcommand{\arraystretch}{1.08}
\resizebox{\columnwidth}{!}{
\begin{tabular}{llcrc}
\toprule
\textbf{Dataset} &
\textbf{Spatial Annotation} &
\textbf{Scene} &
\textbf{Frames} &
\textbf{Type} \\
\midrule

\multicolumn{5}{l}{\textit{2D detection and tracking datasets}} \\

Anti-UAV-RGBT~\citeyearpar{Anti-UAV-RGBT}
& 2D Box & Out. & $\sim$297,000 & Real \\

DUT Anti-UAV~\citeyearpar{DUTAntiUAV}
& 2D Box & Out. & $\sim$10,000 & Real \\

Mittal et al.~\citeyearpar{Mittal}
& 2D Box & Out. & 2,024 & Sim. \\

Dieter et al.~\citeyearpar{Dieter}
& 2D Box & Out. & 50,552 & Real/Sim. \\

Anti-UAV410~\citeyearpar{Anti-UAV410}
& 2D Box & Out. & 150,000 & Real \\

MMAUD~\citeyearpar{Mmaud}
& 2D Box + 3D Pos. & Out. & $\sim$51,000 & Real \\

M3D~\citeyearpar{M3D}
& 2D Box & Out. & 83,999 & Real/Sim. \\

DrIFT~\citeyearpar{DrIFT}
& 2D Box & Out. & 47,991 & Real/Sim. \\

\midrule
\multicolumn{5}{l}{\textit{3D detection and pose datasets}} \\

DronePose~\citeyearpar{DronePose}
& 2D Box + 6-DoF & In. & 55,988 & Sim. \\

Hwang et al.~\citeyearpar{DroneKey}
& 2D Key. + 6-DoF & Out. & 11,200 & Sim. \\

6DroneSyn~\citeyearpar{DroneKeyPP}
& 2D Box + 6-DoF & Out. & 52,920 & Sim. \\

MAV6D~\citeyearpar{MAV6D}
& 2D Box + 6-DoF & In. & 33,489 & Real \\

FW-UAV6DPose~\citeyearpar{FWUAV6DPose}
& 2D Box + 6-DoF & Out. & 15,325 & Sim. \\

UAV-MM3D~\citeyearpar{UAVMM3D}
& 2D/3D Box + 6-DoF & Out. & 400,000 & Sim. \\

\midrule
\textbf{AntiUAV3D (Ours)}
& \textbf{2D/3D Box + 6-DoF}
& \textbf{Out.}
& \textbf{754,480}
& \textbf{Real/Sim.} \\

\bottomrule
\end{tabular}}
\caption{Comparison of representative UAV and anti-UAV datasets.
``--'' indicates unavailable or unreported information.
``In.'' and ``Out.'' denote indoor and outdoor scenes, respectively.}
\label{tab:dataset_comparison}

\end{table}

\section{Related Work} 
\paragraph{UAV perception datasets.} 
Most UAV perception datasets focus on 2D detection and tracking. Anti-UAV provides visible and thermal infrared videos with 2D bounding boxes \cite{jiang2021antiuav}, DUT Anti-UAV contains visible-light detection and tracking data \cite{zhao2022vision}, and CST Anti-UAV focuses on tiny UAV tracking in complex thermal scenes \cite{xie2025cst}. General-purpose 3D datasets such as Objectron \cite{ahmadyan2021objectron} and Omni3D \cite{brazil2023omni3d} provide 3D annotations for common objects, while UAV3D mainly studies ground-object perception from onboard UAV cameras \cite{ye2024uav3d}. As summarized in Table~\ref{tab:dataset_comparison}, existing anti-UAV datasets generally lack 3D annotations, whereas UAV pose datasets are often limited to specific aircraft models or synthetic data. In contrast, AntiUAV3D provides large-scale real and simulated data with 3D bounding boxes and 6-DoF poses for outdoor airborne objects. 

\paragraph{Monocular 3D object detection.} 
Monocular 3D detection estimates object location, size, and orientation from a single image. M3D-RPN introduces depth-aware convolutions \cite{brazil2019m3drpn}, while MonoPair exploits spatial relationships \cite{chen2020monopair}. MonoFlex fuses geometric depth cues via uncertainty \cite{zhang2021monoflex}, GUPNet models projection uncertainty \cite{lu2021gupnet}, and MonoRUn propagates reconstruction-based uncertainty \cite{chen2021monorun}. MonoDTR \cite{huang2022monodtr} and MonoDETR \cite{zhang2023monodetr} incorporate depth-aware Transformer representations. Related studies explore 3D geometric learning \cite{zha2024lcm,zha2025pma,zha2026casl}. However, monocular detectors mainly target ground objects with limited roll and pitch, whereas UAVs are small, distant, and arbitrarily oriented.

\paragraph{UAV 6-DoF pose estimation.} 
Existing UAV 6-DoF pose methods commonly estimate structural keypoints and recover pose through geometric solvers. Jin et al. combine relational graph-based keypoint prediction with PnP \cite{jin2019dronepose}; DronePose uses synthetic data and differentiable silhouette supervision \cite{DronePose}; and Fan et al. exploit aircraft keypoints and structural constraints \cite{fan2021aircraftpose}. More recent methods employ distance-aware keypoint heatmaps for in-flight UAV pose estimation \cite{jeong2026uavpose} or decouple translation and rotation prediction for fixed-wing UAVs \cite{FWUAV6DPose}. These approaches are often restricted by predefined keypoints, specific UAV structures, or controlled scenarios. In contrast, our method integrates 6-DoF pose estimation into monocular 3D detection and further uses the predicted roll and pitch for rotation-aware geometric depth estimation.

\begin{figure}[t]
    \centering
    \includegraphics[width=\columnwidth]{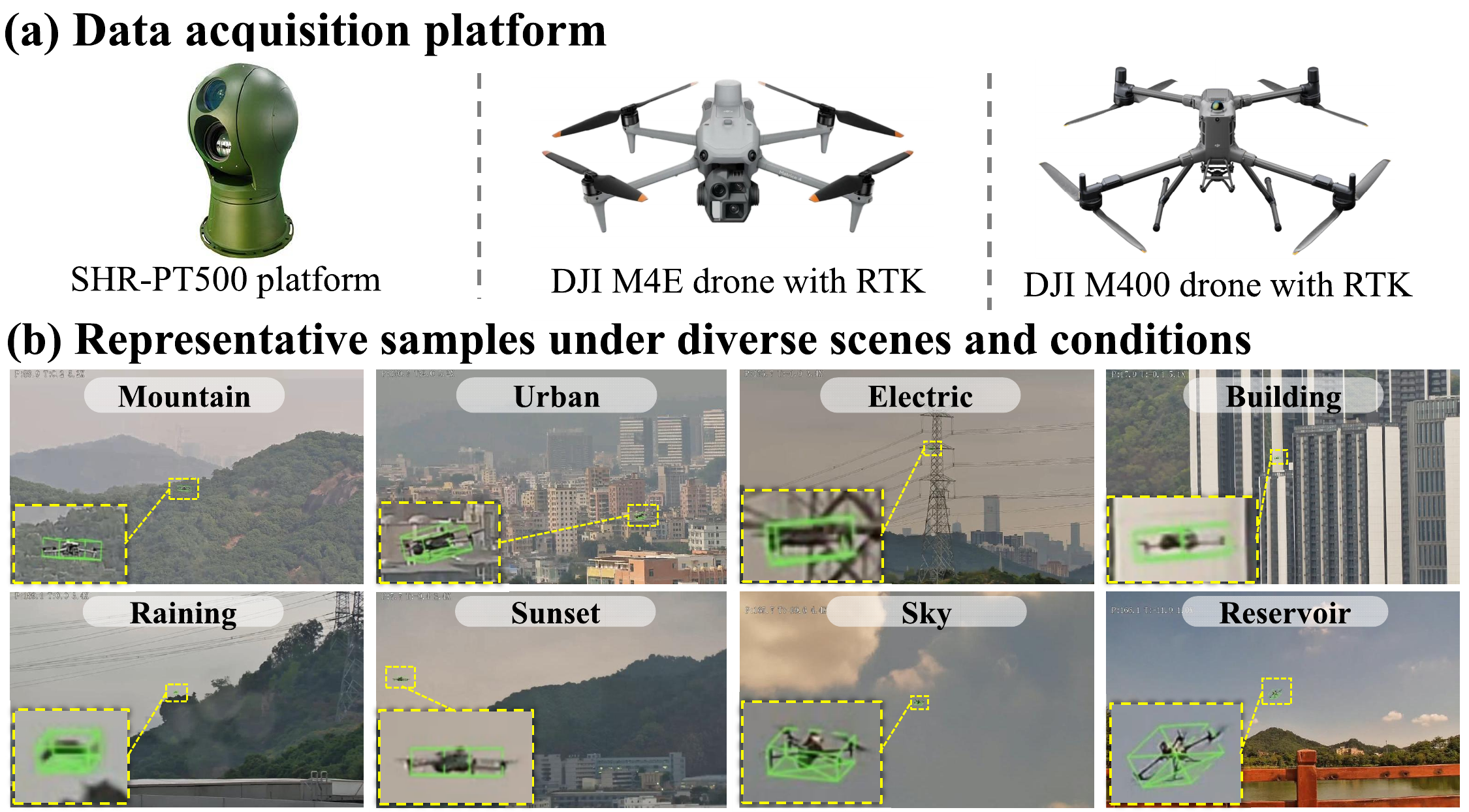}
    \caption{(a) Data-collection devices. (b) Representative samples under diverse scenes and conditions.}
    \label{fig:real_samples}
\end{figure}

\section{AntiUAV3D Dataset}

\subsection{AntiUAV3D-real}

\paragraph{Data acquisition.}
To construct AntiUAV3D-real, we conducted multiple outdoor flight experiments at multiple observation sites at different times, backgrounds, and weather conditions. Two UAV models were used as aerial objects: DJI M4E, with unfolded dimensions of $307.0\times387.5\times149.5$\, mm, and DJI M400, with unfolded dimensions of $980\times760\times480$\, mm. Data were captured using an SHR-PT500 electro-optical platform integrating an RGB camera, as shown in Fig.~\ref{fig:real_samples}. The RGB camera employs a 1/1.8-inch CMOS sensor with a resolution of $1920\times1080$ and a 16.7--1000\, mm lens supporting $60\times$ optical zoom. The recording system synchronously stored the platform azimuth and elevation, camera focal length, and field of view.

Before acquisition, the platform and UAVs were calibrated and registered to a common local North--East--Down (NED) coordinate frame. The onboard Real-Time Kinematic (RTK) systems provided fixed-solution accuracies of $1\,\mathrm{cm}+1\,\mathrm{ppm}$ horizontally and $1.5\,\mathrm{cm}+1\,\mathrm{ppm}$ vertically. The flight logs recorded the UAV longitude, latitude, altitude, heading, and attitude with unified timestamps, providing accurate references for 3D annotation.

\begin{figure}[t]
    \centering
    \includegraphics[width=\columnwidth]{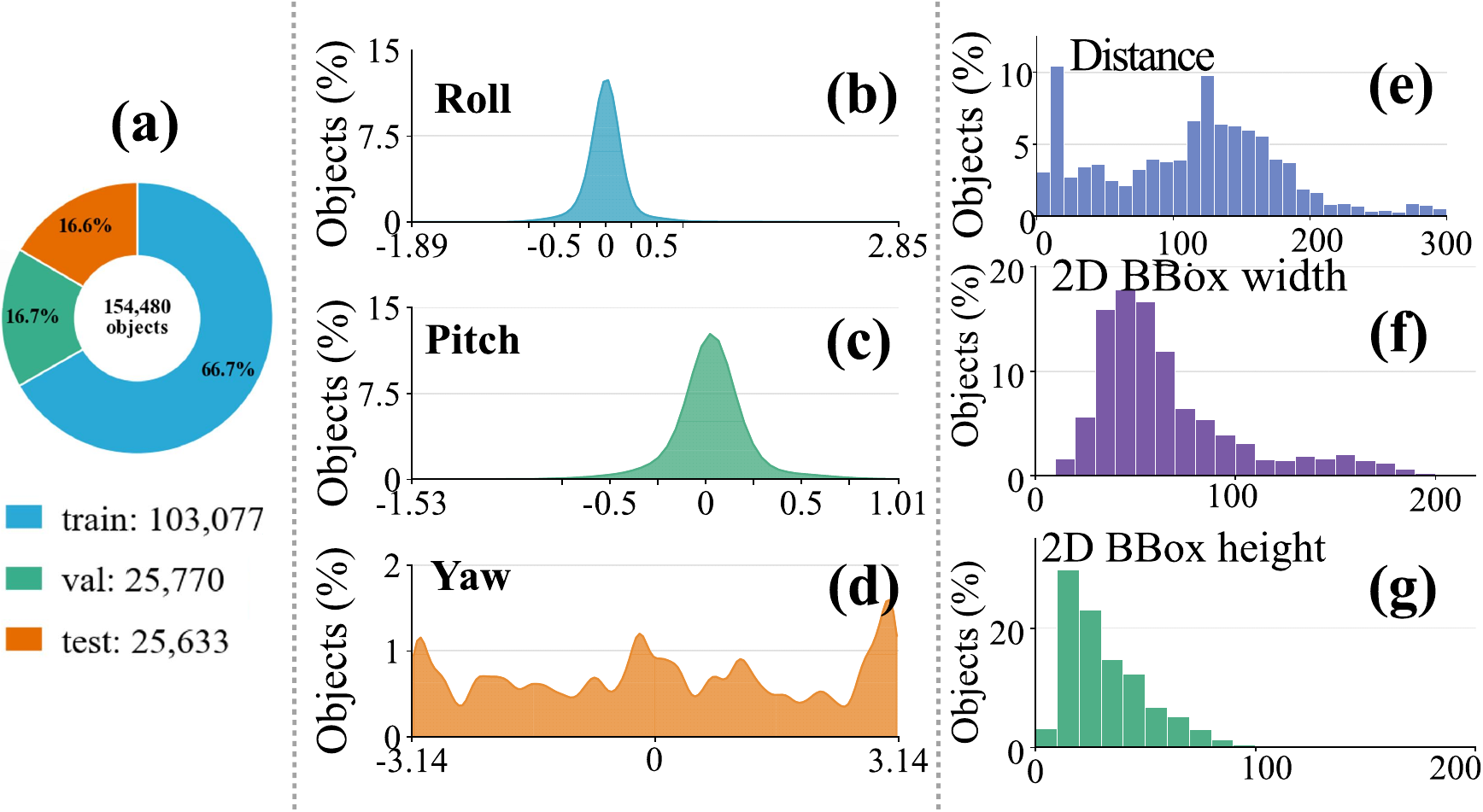}
    \caption{Statistics of AntiUAV3D-real: (a) Train/val/test split; (b) (c) (d) Orientation distributions; (e) Distance distribution; (f) (g) 2D box size distributions.}
    \label{fig:real_stats}
\end{figure}
\begin{figure*}[t]
    \centering
    \includegraphics[width=\linewidth]{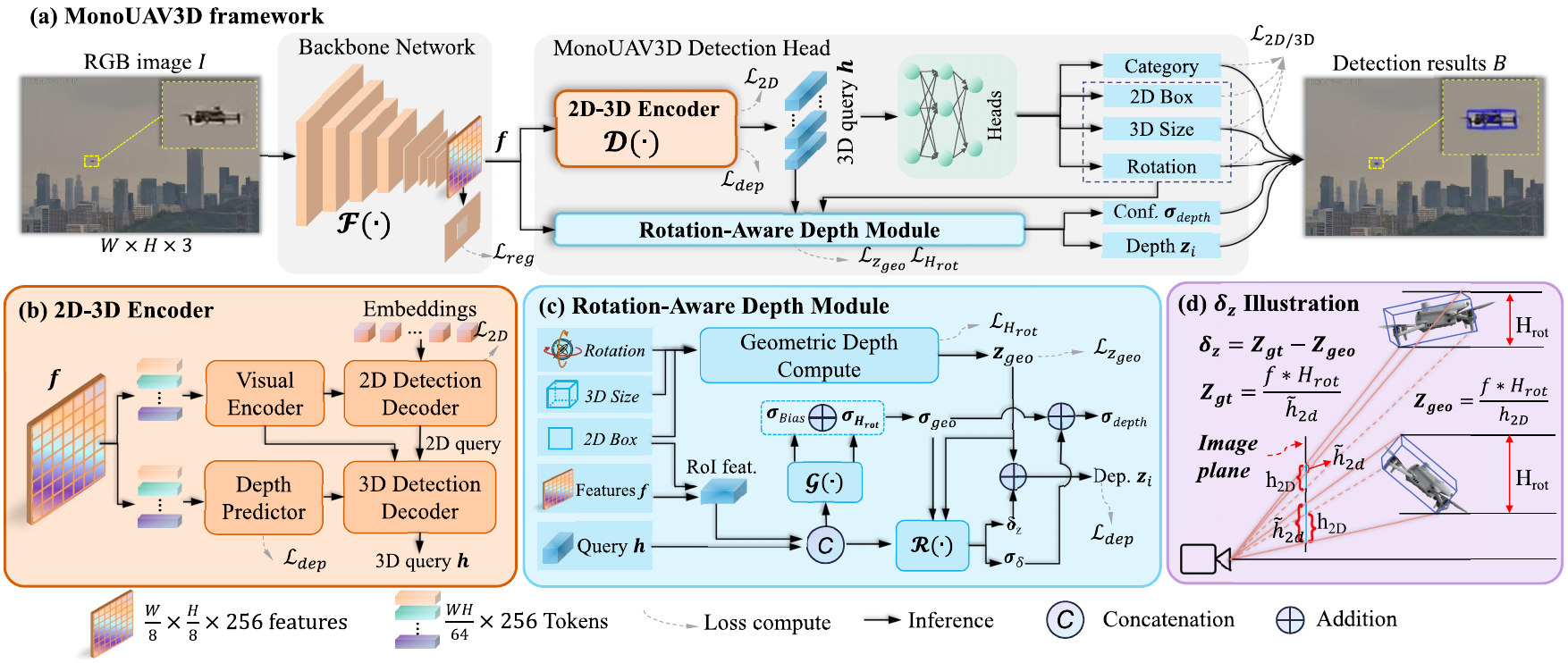}
    \caption{(a) The MonoUAV3D framework. (b) The 2D--3D encoder for generating depth-aware object queries. (c) The proposed rotation-aware depth module for depth and confidence estimation. (d) Illustration of $\delta_z$.}
    \label{fig:method_overview}
\end{figure*}

\paragraph{Temporal synchronization.}
The raw video streams, camera states, and UAV flight logs were first aligned according to their timestamps. Since the UAV flight records were recorded at 10 FPS, they were temporally interpolated onto the same 25 FPS timeline as the RGB frames and camera states. Frame-level correspondences were subsequently established among the RGB images, camera parameters, and interpolated UAV position and orientation records. This synchronization ensures that each image frame is associated with the corresponding camera state and UAV 6-DoF pose.

\paragraph{3D annotation generation.}
For each synchronized frame, the UAV position was transformed from the global coordinate system to the camera coordinate system using the camera pose and UAV RTK trajectory. The UAV dimensions and attitude were then used to construct an oriented 3D bounding box, which was projected onto the image plane to obtain the projected 3D center and 2D bounding box. Each annotation includes the object category, 3D location, physical size, roll, pitch, yaw, 2D projection, and trajectory identity. To reduce errors caused by small synchronization offsets, camera-parameter deviations, and flight-log noise, we performed manual temporal calibration and frame-level inspection. Inaccurate projections were corrected.

\paragraph{Dataset statistics.}
AntiUAV3D-real contains 154,480 annotated frames, including 103,077 training, 25,770 validation, and 25,633 test frames. As shown in Fig.~\ref{fig:real_stats}(a), the validation set consists of non-overlapping video clips sampled from the same sequences as the training set, whereas the test set contains entirely unseen sequences to evaluate cross-sequence generalization. Fig.~\ref{fig:real_stats}(e) shows that object distances span approximately 0--300\,m and most 2D bounding boxes are small. Roll and pitch are mostly concentrated within approximately $\pm30^\circ$ and $\pm30^\circ$, respectively, whereas yaw covers a broad range (see Fig.~\ref{fig:real_stats}(b)-(d)).

\subsection{AntiUAV3D-sim}
To complement the limited object categories and environmental diversity of the real-world subset, we construct AntiUAV3D-sim, containing 600,000 synthetic frames generated in the CARLA simulation environment. Additional details about the simulation environment, aircraft models, data-generation procedure, and statistical distributions are provided in the supplementary material.

\begin{table*}[t]
\centering
\setlength{\tabcolsep}{4.5pt}
\renewcommand{\arraystretch}{1.15}
\resizebox{\textwidth}{!}{
\begin{tabular}{ll|ccccc|ccc|ccc}
\toprule
\multirow{2}{*}{\textbf{Methods}} &
\multirow{2}{*}{\textbf{Venues}} &
\multicolumn{5}{c|}{\textbf{All}} &
\multicolumn{3}{c|}{\textbf{3D AP} $\uparrow$} &
\multicolumn{3}{c}{\textbf{UDS} $\uparrow$} \\
\cmidrule(lr){3-7}
\cmidrule(lr){8-10}
\cmidrule(lr){11-13}
& &
\textbf{AOE} ($^\circ$) $\downarrow$ &
\textbf{ATE} (m) $\downarrow$ &
\textbf{ASE} (cm) $\downarrow$ &
\textbf{3D AP} $\uparrow$ &
\textbf{UDS} $\uparrow$ &
\textbf{0--100} &
\textbf{100--200} &
\textbf{200--300} &
\textbf{0--100} &
\textbf{100--200} &
\textbf{200--300} \\
\midrule
GUPNet~\cite{lu2021gupnet}
& ICCV 21
& 19.91 & 13.25 & 2.31 & 15.88 & 37.98
& 14.62 & 18.53 & 6.27
& 34.04 & 40.71 & 27.86 \\

DEVIANT~\cite{kumar2022deviant}
& ECCV 22
& 28.21 & 11.74 & 2.73 & 12.19 & 33.61
& 14.56 & 12.29 & 2.85
& 33.86 & 33.57 & 27.62 \\

Omni3D~\cite{brazil2023omni3d}
& CVPR 23
& 46.81 & 7.62 & 16.10 & 6.18 & 19.06
& 10.34 & 4.52 & 1.74
& 18.71 & 18.54 & 12.69 \\

MonoDETR~\cite{zhang2023monodetr}
& ICCV 23
& 20.14 & 11.15 & 9.92 & 23.03 & 40.14
& 26.95 & 25.12 & 2.61
& 39.27 & 42.55 & 24.15 \\

MonoCD~\cite{yan2024monocd}
& CVPR 24
& 25.12 & 7.38 & 2.13 & 17.27 & 38.00
& 16.70 & 23.99 & 2.14
& 35.14 & 42.73 & 27.10 \\

MonoDGP~\cite{pu2025monodgp}
& CVPR 25
& \textbf{14.35} & 7.14 & 2.67 & 30.74 & 48.11
& 35.03 & 31.90 & 6.09
& 47.72 & 50.43 & 31.97 \\

MonoCoP~\cite{zhang2025monocop}
& CVPR 26
& \underline{15.23} & 7.88 & 2.48 & 28.82 & 46.86
& 32.97 & 31.79 & 5.58
& 47.30 & 49.58 & 30.29 \\
\midrule

\textbf{MonoUAV3D (Ours)}

& --
& 16.98 & \textbf{5.23} & \underline{0.70}
& \underline{40.57} & \underline{52.85}
& \underline{50.06} & \textbf{41.45} & \underline{6.72}
& \underline{58.29} & \underline{54.66} & \underline{32.16} \\

\textbf{MonoUAV3D$^\dagger$ (Ours)}
& --
& 15.41 & \underline{5.25} & \textbf{0.45}
& \textbf{41.62} & \textbf{53.87}
& \textbf{53.47} & \underline{40.95} & \textbf{6.92}
& \textbf{62.13} & \textbf{54.72} & \textbf{32.45} \\
\bottomrule
\end{tabular}}

\caption{Results on the AntiUAV3D-real test set. Bold and underlined values indicate the best and second-best results. $^\dagger$ denotes pretraining on AntiUAV3D-sim.}
\label{tab:main_results}
\end{table*}

\begin{table}[t]
\centering
\setlength{\tabcolsep}{2.5pt}
\renewcommand{\arraystretch}{1.12}
\resizebox{\columnwidth}{!}{
\begin{tabular}{cccc|ccccc}
\toprule
\textbf{HTL} &
\textbf{RGD} &
\textbf{LRC} &
\textbf{UC} &
\textbf{AOE} ($^\circ$) $\downarrow$ &
\textbf{ATE} (m) $\downarrow$ &
\textbf{ASE} (cm) $\downarrow$ &
\textbf{3D AP} $\uparrow$ &
\textbf{UDS} $\uparrow$ \\
\midrule
$\times$ & $\times$ & $\times$ & $\times$
& \textbf{11.53} & 9.96 & 0.47 & 15.37 & 41.71 \\

\checkmark & \checkmark & $\times$ & $\times$
& 21.65 & 4.43 & 0.48 & 44.57 & 53.61 \\

\checkmark & \checkmark & \checkmark & $\times$
& 21.36 & 4.27 & 0.64 & 46.48 & 54.60 \\

$\times$ & \checkmark & \checkmark & \checkmark
& 20.84 & 4.18 & 0.45 & 45.39 & 54.25 \\

\checkmark & \checkmark & \checkmark & \checkmark
& 18.24 & \textbf{4.03} & \textbf{0.43}
& \textbf{47.75} & \textbf{56.18} \\
\bottomrule
\end{tabular}}

\caption{Ablation study of the proposed components on the AntiUAV3D-real validation set. Bold values indicate the best results.}
\label{tab:depth_ablation}
\end{table}

\section{MonoUAV3D Method}

\subsection{Overall Framework}

As shown in Fig.~\ref{fig:method_overview}(a), MonoUAV3D follows a query-based monocular 3D detection framework~\cite{pu2025monodgp}. Given an RGB image $\mathbf{I}$, the backbone $\mathcal{F}(\cdot)$ extracts multi-scale features $\mathbf{f}$, which are processed by the 2D--3D encoder $\mathcal{D}(\cdot)$. As detailed in Fig.~\ref{fig:method_overview}(b), the encoder combines a visual encoder, an auxiliary depth predictor, and cascaded 2D and 3D detection decoders to generate depth-aware 3D queries $\mathbf{h}$. The MonoUAV3D Detection head then estimates the object category, 2D bounding box, 3D size, and rotation. The final object depth $z_i$ and its uncertainty $\sigma_{\mathrm{depth}}$ are estimated by the proposed Rotation-Aware Depth (RAD) module shown in Fig.~\ref{fig:method_overview}(c). Fig.~\ref{fig:method_overview}(d) illustrates the geometric-depth discrepancy caused by perspective projection and UAV rotation, which motivates the residual correction $\delta_z$.

\subsection{Rotation-Aware Depth (RAD) Module}
Conventional geometric depth estimation commonly uses a fixed object height, which is unsuitable for freely rotating UAVs because roll and pitch alter their camera-vertical physical height. We therefore introduce a Rotation-Aware Depth (RAD) module consisting of rotation-aware geometric depth (RGD) estimation, local residual correction (LRC), and uncertainty calibration (UC).

\paragraph{Rotation-aware geometric depth (RGD).}
MonoUAV3D represents each roll or pitch angle $a\in\{r,p\}$ using $K$ angular bins. For the $k$-th bin, the detection head predicts a classification logit $q_k^a$ and an intra-bin residual $\Delta_k^a$, yielding the angle hypothesis
\begin{equation}
\theta_k^a=c_k+\Delta_k^a,
\end{equation}
where $c_k$ denotes the bin center. Instead of selecting a single bin using the non-differentiable \texttt{argmax}, we assign a soft probability to each hypothesis:
\begin{equation}
\pi_k^a=
\frac{\exp(q_k^a/\tau)}
{\sum_{j=1}^{K}\exp(q_j^a/\tau)},
\qquad
\sum_{k=1}^{K}\pi_k^a=1,
\end{equation}
where $\tau$ controls the sharpness of the distribution.

Because the camera-vertical physical height depends on $|\sin a|$ and $|\cos a|$, we compute their probability-weighted values over all angle hypotheses:
\begin{equation}
S_a=\sum_{k=1}^{K}\pi_k^a|\sin\theta_k^a|,
\qquad
C_a=\sum_{k=1}^{K}\pi_k^a|\cos\theta_k^a|.
\end{equation}
This soft decoding preserves information from multiple plausible orientations and enables end-to-end optimization of the geometric-depth branch.

Given the predicted size $(l,w,h)$, the camera-vertical physical height is computed as
\begin{equation}
\label{eq:rotated_height}
H_{\mathrm{rot}}
=
lS_p+wC_pS_r+hC_pC_r.
\end{equation}
Yaw does not affect the camera-vertical height and is therefore omitted. The rotation-aware geometric depth is then obtained from the pinhole camera model:
\begin{equation}
\label{eq:geometric_depth}
z_{\mathrm{geo}}
=
\frac{f_yH_{\mathrm{rot}}}
{h_{\mathrm{2D}}},
\end{equation}
where $f_y$ and $h_{\mathrm{2D}}$ denote the vertical focal length and the predicted 2D bounding-box height, respectively.

\paragraph{Local residual correction (LRC).}
As illustrated in Fig.~\ref{fig:method_overview}(d), the camera-vertical physical height $H_{\mathrm{rot}}$ is defined in 3D space as the vertical distance between the highest and lowest points of the oriented 3D bounding box. Ideally, its projection onto the image plane corresponds to a height $\widetilde{h}_{\mathrm{2D}}$. However, due to perspective projection and visual occlusion, $\widetilde{h}_{\mathrm{2D}}$ may differ from the observed 2D bounding-box height $h_{\mathrm{2D}}$. Consequently, the geometric depth computed from $h_{\mathrm{2D}}$ may deviate from the ground-truth depth. This discrepancy motivates LRC to predict the remaining depth residual.

For each predicted 2D box $b_i$, ROI Align and average pooling are applied to the fused feature map $\mathbf{f}$ to extract a local object embedding:
\begin{equation}
\mathbf{e}_i
=
\operatorname{Proj}
\left(
\operatorname{AvgPool}
\left(
\operatorname{ROIAlign}(\mathbf{f},b_i)
\right)
\right).
\end{equation}
The residual head jointly uses the decoder query $\mathbf{h}_i$, local object embedding $\mathbf{e}_i$, geometric depth $z_{\mathrm{geo},i}$, and its uncertainty $\sigma_{\mathrm{geo},i}$:
\begin{equation}
\left[
\delta z_i,
\log\sigma_{\delta,i}
\right]
=
\mathcal{R}
\left(
[
\mathbf{h}_i;
\mathbf{e}_i;
z_{\mathrm{geo},i};
\log\sigma_{\mathrm{geo},i}
]
\right),
\end{equation}
where $\sigma_{\mathrm{geo},i}$ is defined in Eq.~\ref{eq:geo_uncertainty}. The geometric depth provides an explicit metric prior for residual regression, while its uncertainty indicates the reliability of this prior. When the geometric estimate is reliable, the residual head learns only a small correction; when it is uncertain, the network can predict a stronger correction using the local visual cues. The final depth prediction is obtained by
\begin{equation}
\label{eq:final_depth}
z_i
=
z_{\mathrm{geo},i}
+
\delta z_i,
\end{equation}
with a small positive lower bound applied to ensure a physically valid depth value.

\paragraph{Uncertainty calibration (UC).}
To estimate the reliability of the geometric depth, the decoder query and local object embedding are fed into an uncertainty head:
\begin{equation}
[
\log\sigma_{H_{\mathrm{rot}},i},
\log\sigma_{\mathrm{bias},i}
]
=
\mathcal{G}
(
[\mathbf{h}_i;\mathbf{e}_i]
).
\end{equation}
Here, $\sigma_{H_{\mathrm{rot}},i}$ represents the uncertainty associated with the camera-vertical physical height, while $\sigma_{\mathrm{bias},i}$ models additional uncertainty caused by imperfect geometric assumptions and visual ambiguity. They are combined as
\begin{equation}
\label{eq:geo_uncertainty}
\sigma_{\mathrm{geo},i}
=
\sqrt{
\sigma_{H_{\mathrm{rot}},i}^{2}
+
\sigma_{\mathrm{bias},i}^{2}
}.
\end{equation}
The residual head additionally predicts the uncertainty $\sigma_{\delta,i}$ of the depth correction. Assuming that the geometric and residual uncertainties are independent, the uncertainty of the final depth prediction is
\begin{equation}
\label{eq:final_uncertainty}
\sigma_{\mathrm{depth},i}
=
\sqrt{
\sigma_{\mathrm{geo},i}^{2}
+
\sigma_{\delta,i}^{2}
}.
\end{equation}
Both uncertainty-fusion operations are implemented in the logarithmic domain for numerical stability.

\begin{figure*}[t]
    \centering
    \includegraphics[width=1\textwidth]{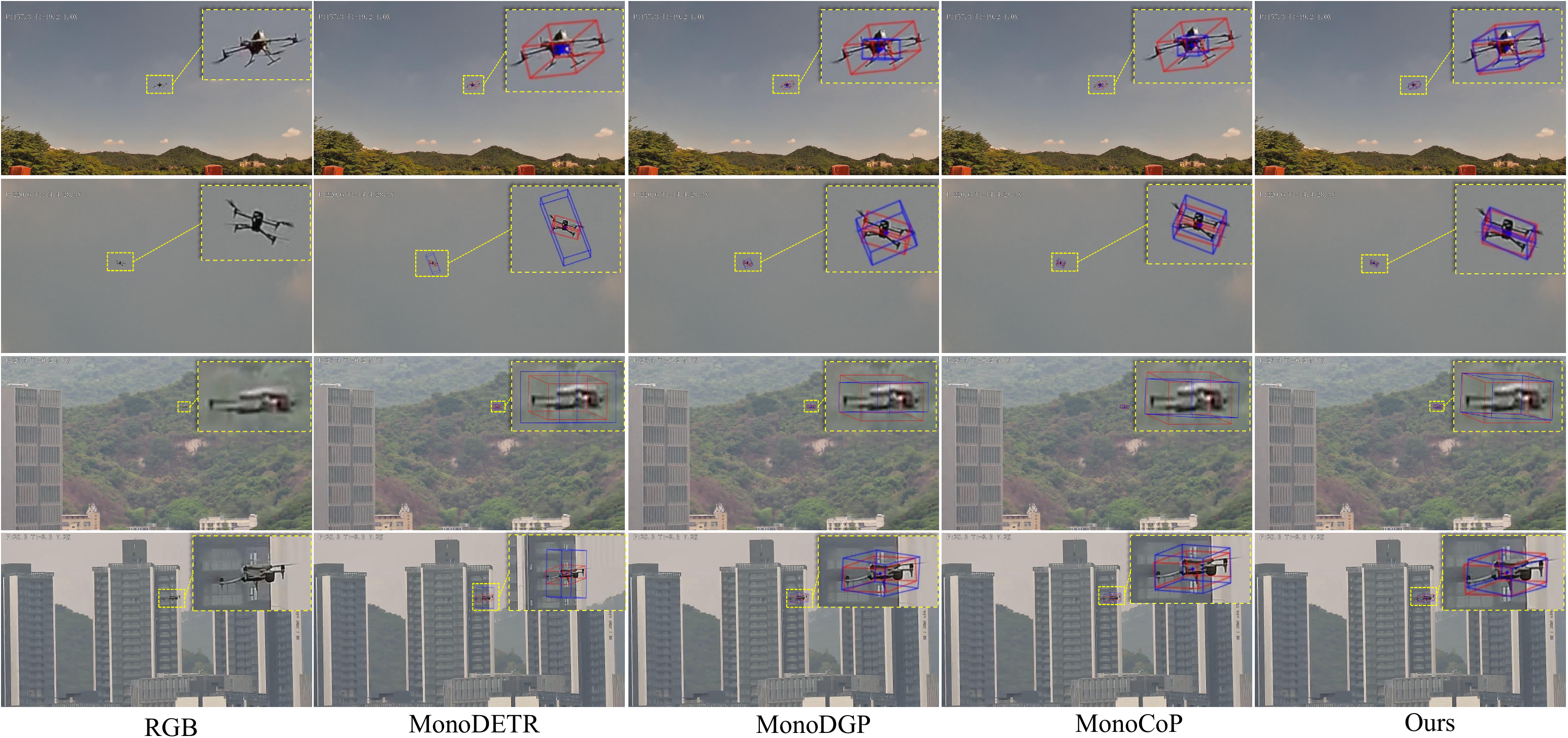}
    \caption{Qualitative results on AntiUAV3D-real test set. Red and blue denote ground-truth and predicted 3D boxes, respectively.}
    \label{fig:qualitative_results}
\end{figure*}

\subsection{Loss Function}

We follow the loss formulation of MonoDGP~\cite{pu2025monodgp}, including the region segmentation loss $\mathcal{L}_{\mathrm{region}}$, depth map regression loss $\mathcal{L}_{\mathrm{depth}}$, 2D detection loss $\mathcal{L}_{\mathrm{2D}}$, and 3D object estimation loss $\mathcal{L}_{\mathrm{3D}}$. Here, $\mathcal{L}_{\mathrm{2D}}$ contains classification, 2D bounding-box regression, GIoU, and projected-center losses, while $\mathcal{L}_{\mathrm{3D}}$ supervises 3D size, orientation, and final center depth.

We additionally introduce geometric depth loss $\mathcal{L}_{z_{\mathrm{geo}}}$ and rotated vertical height loss $\mathcal{L}_{H_{\mathrm{rot}}}$. Both adopt uncertainty-aware Laplace negative log-likelihood:
\begin{equation}
\mathcal{L}_{z_{\mathrm{geo}}}
=
\frac{1}{N}
\sum_{i=1}^{N}
\left(
\sqrt{2}e^{-s_i^g}
|z_{\mathrm{geo},i}-z_{\mathrm{geo},i}^{*}|
+s_i^g
\right),
\end{equation}
\begin{equation}
\mathcal{L}_{H_{\mathrm{rot}}}
=
\frac{1}{N}
\sum_{i=1}^{N}
\left(
\sqrt{2}e^{-s_i^H}
|H_{\mathrm{rot},i}-H_{\mathrm{rot},i}^{*}|
+s_i^H
\right),
\end{equation}
where $s_i^g=\log\sigma_{\mathrm{geo},i}$ and $s_i^H=\log\sigma_{H_{\mathrm{rot}},i}$. The total objective is
\begin{equation}
\begin{split}
\mathcal{L}_{\mathrm{total}}
={}&
\mathcal{L}_{\mathrm{2D}}
+\mathcal{L}_{\mathrm{3D}}
+\lambda\mathcal{L}_{\mathrm{depth}} 
+\frac{\lambda}{L}
\sum_{l=1}^{L}
\mathcal{L}_{\mathrm{region}}^{l} \\
&+\lambda_{\mathrm{geo}}
\mathcal{L}_{z_{\mathrm{geo}}}
+\lambda_H
\mathcal{L}_{H_{\mathrm{rot}}},
\end{split}
\end{equation}
where $\lambda$, $\lambda_{\mathrm{geo}}$, and $\lambda_H$ control the corresponding loss weights.

\begin{table*}[t]
\centering
\setlength{\tabcolsep}{3.5pt}
\renewcommand{\arraystretch}{1.08}

\begin{minipage}[t]{0.49\textwidth}
\centering
\resizebox{\linewidth}{!}{
\begin{tabular}{lccccc}
\toprule
\textbf{Height Mode} &
\textbf{AOE} ($^\circ$) $\downarrow$ &
\textbf{ATE} (m) $\downarrow$ &
\textbf{ASE} (cm) $\downarrow$ &
\textbf{3D AP} $\uparrow$ &
\textbf{UDS} $\uparrow$ \\
\midrule
$H$
& 20.32 & 5.16 & 1.08 & 32.87 & 48.21 \\
$\gamma H$
& 19.84 & 4.66 & 1.04 & 43.24 & 53.27 \\
$\alpha L+\beta W+\lambda H$
& 18.63 & 4.20 & 0.95 & 46.09 & 55.06 \\
\textbf{Angle-aware $H$}
& \textbf{18.24} & \textbf{4.03} & \textbf{0.43}
& \textbf{47.75} & \textbf{56.18} \\
\bottomrule
\end{tabular}}
\centerline{\small (a) Vertical-height formulation}
\end{minipage}
\hfill
\begin{minipage}[t]{0.49\textwidth}
\centering
\resizebox{\linewidth}{!}{
\begin{tabular}{lcccc}
\toprule
\textbf{Method} &
\textbf{3D AP} $\uparrow$ &
\textbf{UDS} $\uparrow$ &
\textbf{\#Param. (M)} &
\textbf{GFLOPs} $\downarrow$ \\
\midrule
MonoDETR
& 32.78 & 47.21 & 37.40 & 66.71 \\
MonoDGP
& 41.88 & 54.75 & 41.90 & 76.07 \\
MonoCoP
& 39.45 & 53.23 & 42.45 & 76.41 \\
\textbf{MonoUAV3D (Ours)}
& \textbf{47.75} & \textbf{56.18} & 41.59 & 78.58 \\
\bottomrule
\end{tabular}}
\centerline{\small (b) Accuracy and complexity}
\end{minipage}

\begin{minipage}[t]{0.49\textwidth}
\centering
\resizebox{\linewidth}{!}{
\begin{tabular}{lccccc}
\toprule
\textbf{LRC Input} &
\textbf{AOE} ($^\circ$) $\downarrow$ &
\textbf{ATE} (m) $\downarrow$ &
\textbf{ASE} (cm) $\downarrow$ &
\textbf{3D AP} $\uparrow$ &
\textbf{UDS} $\uparrow$ \\
\midrule
w/o $\mathbf{f}_{\mathrm{roi}}$
& 20.62 & 4.77 & 0.51 & 44.78 & 54.00 \\
w/o $z_{\mathrm{geo}},\sigma_{\mathrm{geo}}$
& 19.61 & 4.97 & 0.43 & 42.76 & 53.24 \\
\textbf{MonoUAV3D (Ours)}
& \textbf{18.24} & \textbf{4.03} & \textbf{0.43}
& \textbf{47.75} & \textbf{56.18} \\
\bottomrule
\end{tabular}}
\centerline{\small (c) Local residual correction}
\end{minipage}
\hfill
\begin{minipage}[t]{0.49\textwidth}
\centering
\resizebox{\linewidth}{!}{
\begin{tabular}{lccccc}
\toprule
\textbf{Uncertainty Mode} &
\textbf{AOE} ($^\circ$) $\downarrow$ &
\textbf{ATE} (m) $\downarrow$ &
\textbf{ASE} (cm) $\downarrow$ &
\textbf{3D AP} $\uparrow$ &
\textbf{UDS} $\uparrow$ \\
\midrule
w/o $\sigma_{H_{\mathrm{rot}}}$
& 22.12 & 4.70 & 0.54 & 41.69 & 52.04 \\
w/o $\sigma_{\delta}$
& 20.01 & 4.16 & 0.45 & 46.67 & 55.11 \\
\textbf{MonoUAV3D (Ours)}
& \textbf{18.24} & \textbf{4.03} & \textbf{0.43}
& \textbf{47.75} & \textbf{56.18} \\
\bottomrule
\end{tabular}}
\centerline{\small (d) Depth uncertainty modeling}
\end{minipage}

\caption{Further analysis on the AntiUAV3D-real validation set. (a) Different formulations of the camera-vertical physical height. The coefficients $\gamma$, $\alpha$, $\beta$, and $\lambda$ are learned by the network. (b) Accuracy and computational complexity. (c) Inputs of the local residual correction. (d) Depth uncertainty modeling. Bold values indicate the best results.}
\label{tab:further_analysis}
\end{table*}

\begin{table}[t]
\centering

\setlength{\tabcolsep}{3.2pt}
\renewcommand{\arraystretch}{1.08}
\resizebox{\columnwidth}{!}{
\begin{tabular}{lccccc}
\toprule
\textbf{RGD Loss} &
\textbf{AOE} ($^\circ$) $\downarrow$ &
\textbf{ATE} (m) $\downarrow$ &
\textbf{ASE} (cm) $\downarrow$ &
\textbf{3D AP} $\uparrow$ &
\textbf{UDS} $\uparrow$ \\
\midrule
w/o $\mathcal{L}_{\mathrm{geo}}$
& 19.02 & 4.33 & 0.45 & 44.75 & 54.44 \\
w/o $\mathcal{L}_{H_{\mathrm{rot}}}$
& 19.55 & 4.22 & 0.58 & 40.38 & 52.08 \\
\textbf{MonoUAV3D (Ours)}
& \textbf{18.24}
& \textbf{4.03}
& \textbf{0.43}
& \textbf{47.75}
& \textbf{56.18} \\
\bottomrule
\end{tabular}}
\caption{Ablation of RGD losses on the AntiUAV3D-real validation set. Bold values indicate the best results.}
\label{tab:rgd_loss_ablation}
\end{table}

\section{Experiments} 

\paragraph{Evaluation metrics.} 
Conventional 3D IoU metrics, such as those used in KITTI~\cite{kitti}, are highly sensitive to small localization errors for distant UAVs. Following nuScenes~\cite{nuscenes}, we therefore match predictions and ground truth using 3D center-distance thresholds: $\{1,2,4,8\}$\,m for UAVs. The distance-based 3D AP is averaged over all thresholds.
We also report average translation error (ATE), average orientation error (AOE), and average size error (ASE).

For these true-positive metrics, predictions are matched to ground truth when the IoU of their projected 2D boxes is at least 0.1.
Inspired by the nuScenes Detection Score (NDS)~\cite{nuscenes}, we propose the UAV Detection Score (UDS), which combines mAP, normalized ATE, AOE, ASE, and mean detection recall (mDR). UDS incorporates recall to emphasize missed detections of small and distant objects. Higher AP, mDR, and UDS indicate better performance, whereas lower ATE, AOE, and ASE are preferred. 

\paragraph{Implementation details.}
We adopt ResNet-50~\cite{he2016deep} as the backbone. The 2D and 3D detection decoders follow MonoDGP~\cite{pu2025monodgp} and employ multi-scale deformable attention. All experiments are conducted on eight NVIDIA A100 GPUs. The model is trained for 45 epochs with a total batch size of 16 and an initial learning rate of $2\times10^{-4}$. We use AdamW~\cite{loshchilov2018} with weight decay for optimization, and reduce the learning rate by a factor of 0.5 at epochs 15, 25, 35, and 40.

\subsection{Main Results} 
Table~\ref{tab:main_results} quantitatively compares our method with representative monocular 3D detectors from the autonomous-driving domain on AntiUAV3D. Without simulated-data pretraining, our model achieves 40.57 3D AP and 52.85 UDS, outperforming MonoDGP by 9.83 and 4.74 points. Pretraining on AntiUAV3D-sim further improves these results to 41.62 and 53.87, respectively. Our method also improves localization and size estimation. The standard model achieves the best ATE of 5.23\,m, while the $^\dagger$ variant obtains the best ASE of 0.45\, cm. Across the 0--100\,m, 100--200\,m, and 200--300\,m ranges, MonoUAV3D achieves 3D AP scores of 50.06, 41.45, and 6.72, with UDS values of 58.29, 54.66, and 32.16, respectively. It consistently outperforms all compared methods across these distance-specific metrics, validating the effectiveness of the proposed rotation-aware depth framework.

\subsection{Qualitative Results}
Figure~\ref{fig:qualitative_results} presents qualitative comparisons among MonoDETR, MonoDGP, MonoCoP, and our method on the AntiUAV3D-real test set. The examples cover UAVs with different distances, scales, orientations, and backgrounds, including extremely small objects with limited visual details.
Compared with MonoDGP and MonoCoP, our method generally produces 3D bounding boxes that are more consistent with the ground truth in object location, physical size, and orientation. The improvement is particularly evident for distant UAVs and objects with large pose variations, where the baseline methods exhibit noticeable depth offsets, scale deviations, or orientation errors. These results qualitatively demonstrate that rotation-aware geometric depth estimation and local residual correction improve the robustness of monocular 3D UAV detection under challenging real-world conditions.

\subsection{Ablation Study}

\paragraph{Component analysis.}
We conduct ablation experiments on the AntiUAV3D-real validation set to evaluate the proposed components. In Table~\ref{tab:depth_ablation}, HTL denotes the training strategy from GUPNet~\cite{lu2021gupnet}, while RGD, LRC, and UC represent rotation-aware geometric depth, local residual correction, and uncertainty calibration, respectively. The first row serves as the baseline, which disables all proposed components and directly regresses a normalized object depth. Introducing HTL and RGD increases 3D AP from 15.37 to 44.57 and reduces ATE from 9.96\,m to 4.43\,m. Adding LRC further improves the localization and detection performance, while removing HTL from the complete model causes consistent degradation. The full model achieves the best ATE, ASE, 3D AP, and UDS, demonstrating the complementary effectiveness of the proposed components.

\paragraph{Vertical-height formulation.}
We further analyze the main design choices of the proposed depth prediction module on the AntiUAV3D-real validation set. Table~\ref{tab:further_analysis}(a) compares different formulations of the camera-vertical physical height. Besides the nominal height $H$, we evaluate a learned scaling formulation $\gamma H$ and a learned linear combination $\alpha L+\beta W+\lambda H$, where all coefficients are learned by the network. The proposed angle-aware formulation achieves the best results on all metrics, demonstrating its effectiveness.

\paragraph{Accuracy--complexity trade-off.}
Table~\ref{tab:further_analysis}(b) compares detection accuracy and model complexity. AntiUAV3D achieves higher 3D AP and UDS than the representative baselines while maintaining a parameter count comparable to MonoDGP, with only a modest increase in computation. This indicates that the performance improvement mainly arises from the proposed depth modeling rather than substantially increased model capacity.

\paragraph{Local residual correction inputs.}
Table~\ref{tab:further_analysis}(c) studies the inputs of the local residual correction branch. Removing either the local ROI feature $\mathbf{f}_{\mathrm{roi}}$ or the geometric depth and its uncertainty $(z_{\mathrm{geo}},\sigma_{\mathrm{geo}})$ reduces 3D AP and UDS. The complete model performs best overall, demonstrating that local visual evidence and geometric-depth confidence provide complementary information for residual depth correction.

\paragraph{Uncertainty calibration.}
Table~\ref{tab:further_analysis}(d) shows that removing either the rotated-height uncertainty $\sigma_{H_{\mathrm{rot}}}$ or residual uncertainty $\sigma_{\delta}$ degrades performance. The larger degradation caused by removing $\sigma_{H_{\mathrm{rot}}}$ indicates that modeling geometric uncertainty is particularly important, while both components contribute to reliable depth estimation.

\paragraph{RGD losses.}
Table~\ref{tab:rgd_loss_ablation} shows that removing either $\mathcal{L}_{\mathrm{geo}}$ or $\mathcal{L}_{H_{\mathrm{rot}}}$ degrades performance. The larger drop without $\mathcal{L}_{H_{\mathrm{rot}}}$ highlights the importance of accurate camera-vertical height estimation for geometric depth prediction.

\section{Conclusion}

In this work, we introduced AntiUAV3D, a large-scale benchmark for monocular 3D UAV detection, comprising 154,480 real-world frames with RTK-assisted annotations and 600,000 simulated frames covering diverse airborne-object categories and environments. We further proposed a geometry-guided detection framework with a rotation-aware depth module. By explicitly modeling the effect of UAV roll and pitch on the camera-vertical physical height, the proposed method obtains a more reliable geometric depth estimate and further refines it through local residual correction and uncertainty calibration. Extensive experiments demonstrate that our method consistently outperforms representative monocular 3D detection approaches and achieves state-of-the-art performance on AntiUAV3D. 
We hope that AntiUAV3D will facilitate future research on long-range UAV 3D perception, while extremely distant and visually ambiguous objects remain important challenges for further investigation.

\section{Acknowledgement} This work was supported in part by the National Natural Science Foundation of China (62602314 and 62672187), the Major Key Project of Pengcheng Laboratory (PCL2025A14 and PCL2025A02), and the Guangdong Basic and Applied Basic Research Foundation (2025B1515120037).

\bibliography{aaai2027}


\end{document}